\documentclass[letterpaper]{article} 
\usepackage{aaai2027}  
\usepackage[hyphens]{url}  
\usepackage{graphicx} 
\usepackage{natbib}  
\usepackage{caption} 
\usepackage{booktabs}
\usepackage{amsmath}
\usepackage{amssymb}

\title{S3D-CLIP: Syntactically-Steered Subspace Distillation for Compositional Vision-Language Models}
\author{
    Siqi Luo\equalcontrib,
    Yuanjun Zhou\equalcontrib,
    Zhenglin Yan,
    Zhuohao Cao,
    Chun Ouyang\corresponding
}
\affiliations{
    College of Intelligent Robotics and Advanced Manufacturing, Fudan University, Shanghai, China\\
    oy\_c@fudan.edu.cn
}

\begin{document}

\maketitle

\begin{abstract}
Contrastive vision--language models enable scalable retrieval through independently indexed global embeddings, but a single global similarity score often obscures attribute bindings and inter-object relations. Existing adaptations either construct composition-specific negatives that can distort CLIP's global space or retain structured, pair-dependent inference, creating a trade-off among compositional accuracy, general capabilities, and retrieval efficiency. We propose S3D-CLIP, a Syntactically-Steered Subspace Distillation framework that uses dependency syntax as training-only privileged supervision, requiring neither constructed negatives nor a test-time parser. Parameter-shared privileged and student paths learn role queries, with feature and relational distillation transferring per-example role targets and cross-example geometry to the parser-free student. These roles condition visual pooling to form attribute and relation cross-modal subspaces, while a preservation objective anchors CLIP's global representation. At inference, cached global embeddings retrieve a top-$K$ shortlist for role-subspace reranking. S3D-CLIP achieves the strongest overall benchmark performance among
the evaluated ViT-B-scale models, particularly for grounded attribute binding and inter-object relations, while preserving strong zero-shot classification and bidirectional retrieval. Controlled comparisons and ablations demonstrate the complementary effects of syntax-guided transfer, role-conditioned pooling, and global preservation. A top-$K$ analysis further shows that retrieval accuracy saturates with a small shortlist, yielding a favorable accuracy--latency trade-off.
\end{abstract}


\section{Introduction}
\label{sec:introduction}

\begin{figure}[!t]
\centering
\includegraphics[width=\columnwidth]{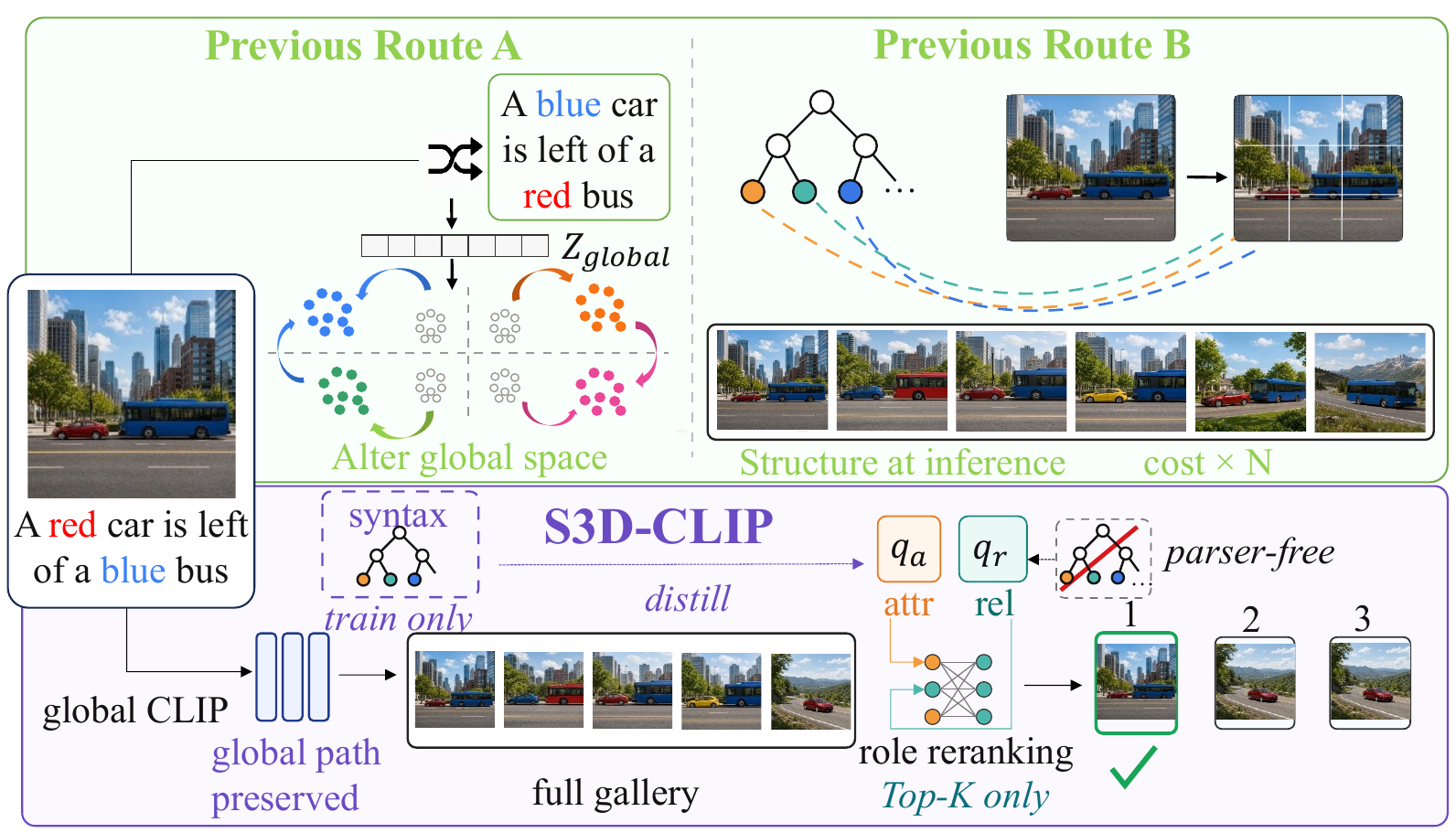}
\caption{Motivation of S3D-CLIP. Prior approaches either risk altering CLIP's global space through constructed negatives or retain costly gallery-wide structured matching. S3D-CLIP distills training-only syntactic supervision into parser-free attribute and relation roles, preserves global retrieval, and restricts role-subspace matching to a top-$K$ shortlist.}
\label{fig:motivation}
\end{figure}

Contrastive vision--language models support open-vocabulary recognition and scalable retrieval by independently mapping images and text into a shared cross-modal space~\citep{radford2021clip}. Global cosine similarity supports coarse matching but can miss swapped attributes and reversed spatial relations~\citep{kang2025ideal}. Winoground and ARO expose such binding failures, while SugarCrepe and SugarCrepe++ control linguistic shortcuts and benign lexical variation~\citep{thrush2022winoground,yuksekgonul2023bags,hsieh2023sugarcrepe,dumpala2024sugarcrepepp}. Compositional matching---especially grounded attribute binding and inter-object relation understanding---is therefore important for reliable vision--language retrieval. Text-encoder analyses further identify language encoding as a major bottleneck~\citep{kamath2023textencoders}.

Existing approaches mainly strengthen supervision with constructed compositions or encode explicit linguistic structure~\citep{yuksekgonul2023bags,peleg2025clic,oldfield2023pos,huang2024structureclip,guo2024vlde}. The former can introduce artifacts and reshape CLIP's global space; the latter can retain parsers, detectors, or gallery-wide pairwise matching at inference. Recent capability-preserving variants avoid some of these costs~\citep{pham2026c2lip,li2026macco}, but fixed or globally collapsed representations cannot adapt to instance-specific bindings. The challenge is therefore to learn deployable attribute and relation structure while preserving global retrieval and restricting pair-dependent interaction to a shortlist.

To separate structural supervision from deployment, we use dependency syntax only during training to distill attribute and relation evidence into roles recoverable from raw captions. We therefore introduce S3D-CLIP, a Syntactically-Steered Subspace Distillation framework that augments CLIP's global matching space with attribute and relation cross-modal subspaces without requiring specially constructed hard negatives or a test-time parser.

S3D-CLIP uses parameter-shared privileged and student text paths. Dependency-derived, BPE-aligned supports restrict privileged role queries to corresponding syntactic evidence, while student queries aggregate the complete valid caption without parser labels. Feature distillation transfers per-example role targets, and relational distillation transfers their cross-example geometry. Student roles then condition attention-based pooling over image patches to form visual counterparts for attribute and relation matching. A preservation objective anchors the adapted global EOT representation to frozen CLIP. At inference, the parser and privileged path are removed: cached global embeddings retrieve a top-$K$ shortlist, and role-subspace similarities rerank only those candidates.

Across compositionality, retrieval, and zero-shot evaluation, S3D-CLIP delivers the strongest overall results among the evaluated
ViT-B-scale models, ranking best or tied-best on eight of ten reported metrics and performing particularly well on grounded attribute binding and inter-object relations. A same-checkpoint control isolates the benefit of role-subspace reranking for image-conditioned matching. The two non-leading cases reflect the method's scope: text-only Replace-TOT cannot use visual role matching, while ImageNet-1K emphasizes object-centric recognition rather than compositional binding. Ablations and top-$K$ analysis support the component design and retrieval efficiency. Our contributions are:
\begin{itemize}
    \item We formulate dependency syntax as training-only privileged supervision and introduce parameter-shared privileged and student paths that learn parser-free attribute and relation representations without specially constructed hard negatives.
    \item We combine feature and relational distillation to transfer per-example role targets and cross-example role geometry, while a global preservation objective constrains the adapted EOT representation toward its frozen CLIP reference.
    \item We construct attribute and relation cross-modal subspaces through role-conditioned visual pooling and integrate them into two-stage retrieval that retains independent global indexing and confines pair-dependent matching to a top-$K$ shortlist.
\end{itemize}
\section{Related Work}
\label{sec:related}

\subsection{Composition-Aware Fine-Tuning}

NegCLIP, TripletCLIP, and CLIC use hard negatives, synthetic pairs, or word-swapped pairs from concatenated examples~\citep{yuksekgonul2023bags,patel2024tripletclip,peleg2025clic}, while SPARCL adds controlled multimodal perturbations and GCS introduces spatially governed counterfactual image--text sets~\citep{li2025sparcl,jia2025gcs}. These methods rely on constructed compositions. C2LIP uses training-only noun phrases for concept-conditioned pooling, but mainly addresses object--attribute binding before global scoring~\citep{pham2026c2lip}.

\subsection{Structured and Disentangled Representations}

Structured methods encode compositional information on the linguistic or visual side. Structure-CLIP encodes scene graphs, while VL-DE combines dependencies with spatial neighborhoods~\citep{huang2024structureclip,guo2024vlde}. PoS-grounded subspaces use fixed projections, whereas COGT retains parsing and generative scoring~\citep{oldfield2023pos,parascandolo2025cogt}. On the visual side, GDE models compositional structure through geodesic decomposition, while UNCHA learns uncertainty-aware part-to-whole alignment in hyperbolic space~\citep{berasi2025notonlytext,kim2026uncha}.

\subsection{Fine-Grained Interaction and Privileged Distillation}

With frozen encoders, matching image regions to caption segments can outperform global scoring on compositional tests~\citep{miranda2026inference}. FILIP's patch--word interaction raises storage and scoring costs~\citep{yao2022filip}. $\beta$-CLIP learns text-conditioned multi-granular alignment, while generative-MLLM analyses highlight patch tokens and prompt-based weighting~\citep{zohra2026bclip,li2025perceive}. MACCO reconstructs parser- and detector-derived concepts, whereas DeGLA uses an EMA teacher and LLM-generated negatives~\citep{li2026macco,hu2025degla}. Prior work links distillation to privileged information and extends it to relations among examples~\citep{lopezpaz2016lupi,park2019rkd}. S3D-CLIP distills syntax-guided attribute and relation features and their cross-example geometry into a parser-free student. It trains without constructed negatives, preserves global retrieval, and confines role interactions to top-$K$ reranking.
\section{Method}
\label{sec:method}

\begin{figure*}[!t]
\centering
\includegraphics[width=\textwidth]{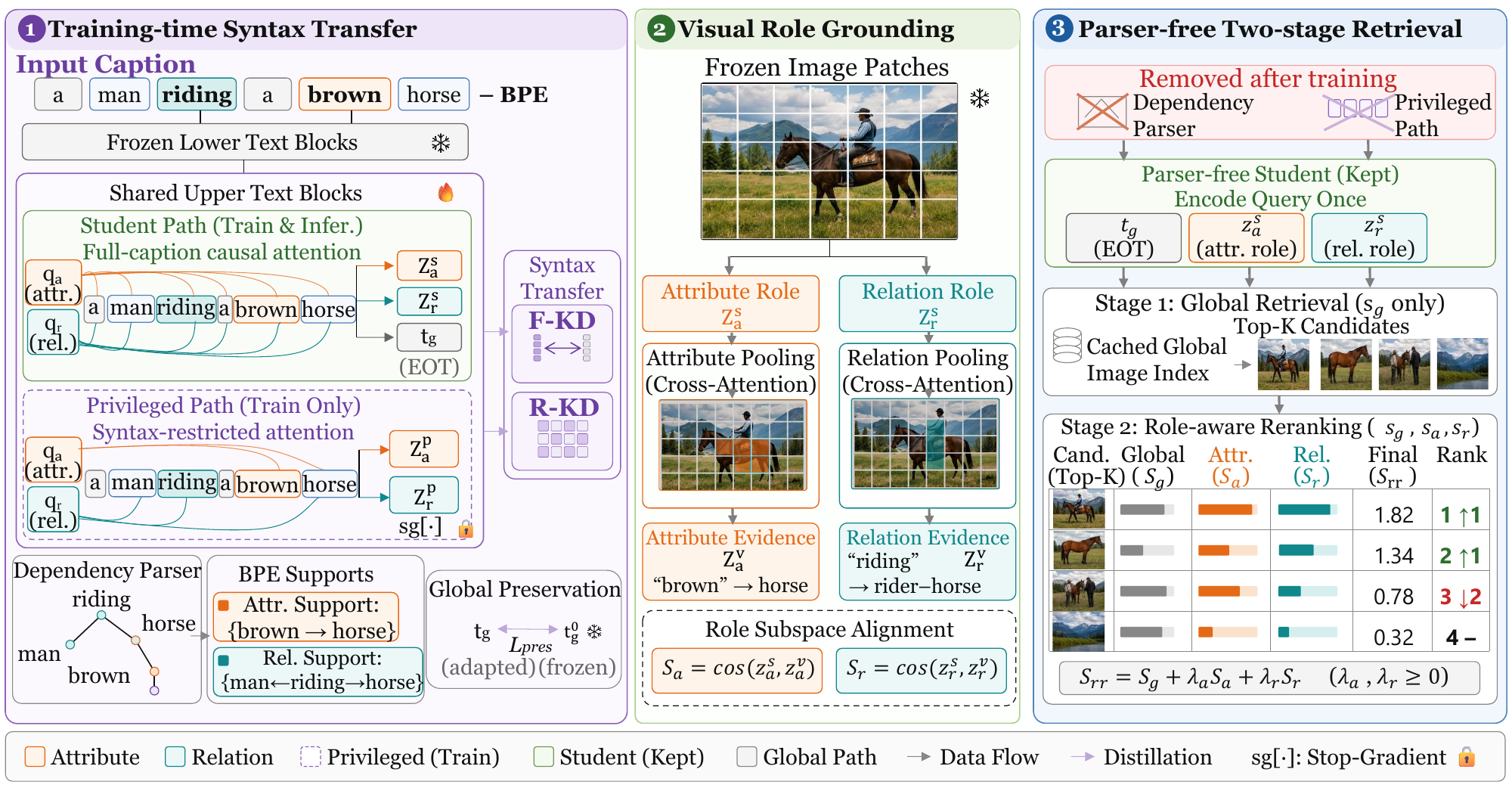}
\caption{Overview of S3D-CLIP. (1) Dependency-derived BPE supports restrict privileged role queries, whose stop-gradient representations supervise the parameter-shared, parser-free student through feature and relational distillation. Global preservation anchors the EOT channel to frozen CLIP. (2) Student roles condition pooling over frozen image patches. The normalized textual and visual role representations induce attribute and relation subspaces for cosine scoring. (3) At inference, the parser and privileged path are removed. Global retrieval selects top-$K$ candidates for reranking by fused global and role scores.}
\label{fig:architecture}
\end{figure*}

As illustrated in Figure~\ref{fig:architecture}, S3D-CLIP separates structural supervision from deployment. During training, parameter-shared student and privileged text paths differ only in role-query visibility. Stop-gradient, syntax-restricted privileged representations supervise parser-free student roles through feature and relational distillation. The student roles pool frozen image patches, while a preservation loss constrains the global EOT channel. At inference, the parser and privileged path are removed; global retrieval produces top-$K$ candidates for role-aware reranking.

\label{sec:formulation}

Let $I$ be an image and $T$ its caption, tokenized as $X=(x_1,\ldots,x_L)$. Using row vectors, a frozen image encoder returns a normalized global embedding $\mathbf{v}_g(I)\in\mathbb{R}^{1\times d}$ and patch features $\mathbf{V}(I)\in\mathbb{R}^{P\times d}$; the adapted text encoder returns a normalized EOT embedding $\mathbf{t}_g(T)\in\mathbb{R}^{1\times d}$. Their global score is
\begin{equation}
s_g(I,T)=\mathbf{v}_g(I)\mathbf{t}_g(T)^{\top}.
\label{eq:global-score}
\end{equation}
The global score in Equation~\ref{eq:global-score} supports independent indexing but makes attribute--entity and relation--participant assignments difficult to preserve.

During training only, a dependency parser constructs a dependency tree $G_T$, from which we extract attribute and relation evidence. Character-span alignment maps this evidence to potentially overlapping BPE-position sets $\mathcal{S}_{a}(T)$ and $\mathcal{S}_{r}(T)$. Specifically, $\mathcal{S}_{a}(T)$ indexes attribute modifiers and their modified entities, whereas $\mathcal{S}_{r}(T)$ indexes relation predicates, predicate modifiers, and participating entities. Let $\mathcal{X}_{\mathrm{valid}}(T)$ denote the non-padding positions from SOT through EOT. For each role $k\in\{a,r\}$, we define a deterministic role-wise validity indicator $g_k(T)\in\{0,1\}$ that specifies whether its syntactic supervision is usable. We set $g_k(T)=1$ only when a valid role structure is extracted and all required parser tokens align reliably to retained BPE positions. The resulting support must satisfy $\varnothing\neq\mathcal{S}_k(T)\subseteq\mathcal{X}_{\mathrm{valid}}(T)$; otherwise, $g_k(T)=0$. During training, $g_k(T)$ excludes invalid role supervision from the corresponding losses. The dependency tree, support sets, and validity indicators are absent at inference.

We learn parser-free student role representations $\mathbf{z}^{s}_{k}(T)$ and align them with query-conditioned visual representations $\mathbf{z}^{v}_{k}(I,T)$. The preservation-regularized global channel provides first-stage retrieval, whereas the role representations provide additional evidence for reranking its candidates.

\subsection{Role-Aware Text Representation}

Let frozen lower text layers produce $\mathbf{H}^{\mathrm{low}}\in\mathbb{R}^{L\times D_t}$, where $D_t$ is the residual width. Before the selected upper layers, we prepend learnable rows $q_a,q_r\in\mathbb{R}^{1\times D_t}$, giving $\mathbf{H}_0=[q_a;q_r;\mathbf{H}^{\mathrm{low}}]$. Let $\mathcal X$ denote caption rows and $r_k$ the row of $q_k$. Below, BPE-position sets are understood as their corresponding caption rows after this two-row offset. Caption rows remain causal and cannot attend to either query, preserving a causal, query-isolated EOT pathway.

The parser-free student instead gives each role query access to the complete valid caption. Its mask $\mathbf{M}^{s}\in\mathbb{R}^{(L+2)\times(L+2)}$ is
\begin{equation}
M^{s}_{ij}=\begin{cases}
0, & i,j\in\mathcal{X},\ j\leq i,\\
0, & i=r_k,\ j\in\mathcal{X}_{\mathrm{valid}},\\
0, & i=j=r_k,\\
-\infty, & \text{otherwise}.
\end{cases}
\label{eq:student-mask}
\end{equation}
Thus each query independently aggregates the full valid caption without parser labels. Let $\overline{\mathbf h}^{x}_{r_k}=\operatorname{LN}_{\mathrm{final}}(\mathbf h^{x}_{r_k})$ denote the post-LayerNorm hidden representation at role-query position $r_k$ for path $x\in\{s,p\}$. The student role representation is
\begin{equation}
\mathbf{z}^{s}_{k}(T)=\operatorname{norm}\!\left(
\overline{\mathbf h}^{s}_{r_k}W^{t}_{k}
\right),\qquad k\in\{a,r\},
\label{eq:student-role}
\end{equation}
where $W^{t}_{k}\in\mathbb{R}^{D_t\times d}$ is role-specific and $\operatorname{norm}$ denotes L2 normalization. Here, ``subspace'' denotes the role-specific normalized cross-modal
matching space jointly induced by $\mathbf z_k^s(T)$ and
$\mathbf z_k^v(I,T)$, rather than a strict linear subspace.

\subsection{Syntactically Guided Privileged Path}

The privileged path receives the same $\mathbf H_0$ and calls the same upper text function $f_{\mathrm{upper}}(\cdot;\theta_{\mathrm{upper}})$, replacing only the role-query rows of the attention mask. For role $k$, the privileged query can read only its aligned syntax-derived support:
\begin{equation}
M^{p}_{r_kj}=\begin{cases}
0, & j\in\mathcal{S}_{k}(T),\\
0, & j=r_k,\\
-\infty, & \text{otherwise},
\end{cases}
\label{eq:privileged-mask}
\end{equation}
while every caption row is identical to the student mask. The privileged role representation is
\begin{equation}
\mathbf{z}^{p}_{k}(T)=\operatorname{sg}\!\left[
\operatorname{norm}\!\left(
\overline{\mathbf h}^{p}_{r_k}W^{t}_{k}
\right)\right],
\label{eq:privileged-role}
\end{equation}
Here, $\operatorname{sg}$ makes distillation asymmetric: the
syntax-restricted privileged output is a moving, structurally
anchored target rather than a fixed/EMA teacher; distillation
gradients flow only through the student realization, while the
in-batch role objective discourages joint collapse. Failed, truncated, or empty alignments set $g_k(T)=0$ and remove that route from the corresponding losses.

\subsection{Query-Conditioned Visual Pooling}

A fixed global vector cannot reallocate evidence for different roles. Each student representation therefore pools frozen patches; denote its derived visual query by $\mathbf u_k$ to distinguish it from the learnable text row $q_k$:
\begin{equation}
\begin{aligned}
\mathbf{u}_k &= \mathbf{z}^{s}_{k}W_Q,\quad
\mathbf{K}=\mathbf{V}W_K,\quad
\mathbf{U}=\mathbf{V}W_V,\\
\boldsymbol{\alpha}_k &= {\rm softmax}\!\left(
\mathbf{K}\mathbf{u}_k^{\top}/\sqrt{d}\right),\quad
\widetilde{\mathbf{v}}_k=\boldsymbol{\alpha}_k^{\top}\mathbf{U}.
\end{aligned}
\label{eq:visual-pooling}
\end{equation}
Here $W_Q,W_K,W_V\in\mathbb{R}^{d\times d}$, $\boldsymbol{\alpha}_k\in\mathbb{R}^{P\times1}$ contains the normalized patch-attention scores induced by role query $k$, and $\widetilde{\mathbf{v}}_k\in\mathbb{R}^{1\times d}$ is pooled evidence. It is fused with global image semantics:
\begin{equation}
\mathbf{z}^{v}_{k}(I,T)=\operatorname{norm}\!\left[
\mathbf{v}_g(I)W^{v}_{k}+\rho_k\widetilde{\mathbf{v}}_k(I,T)W_O
\right],
\label{eq:visual-role}
\end{equation}
where $W^{v}_{k},W_O\in\mathbb{R}^{d\times d}$ and $\rho_k\in\mathbb R$ is a role-specific local-residual coefficient. Image features and $\mathbf u_k(T)$ can be reused, but $\boldsymbol\alpha_k(I,T)$, $\widetilde{\mathbf v}_k(I,T)$, and $\mathbf z_k^v(I,T)$ are pair dependent.

\subsection{Role-Specific Scores and Fusion}

For $k\in\{a,r\}$, the normalized role score is $s_k(I,T)=\langle\mathbf{z}^{v}_{k}(I,T),\mathbf{z}^{s}_{k}(T)\rangle$. For each first-stage candidate,
\begin{equation}
s_{\mathrm{rr}}(I,T)=s_g(I,T)+\lambda_a s_a(I,T)+\lambda_r s_r(I,T).
\label{eq:fusion}
\end{equation}
where $\lambda_a,\lambda_r\geq0$ are fixed validation-selected fusion weights. This is additive role-aware evidence, not input-dependent expert gating.

\subsection{Training Objectives}

Let $\mathcal{B}=\{(I_i,T_i)\}_{i=1}^{B}$ be a minibatch and $\mathcal{B}_k=\{i:g_k(T_i)=1\}$ the valid subset for role $k$, with $n_k=|\mathcal{B}_k|$. For $i,j\in\mathcal{B}_k$, define $L_{ij}^{(k)}=s_k(I_i,T_j)/\tau_{\mathrm{role}}$, where $\tau_{\mathrm{role}}>0$. The visual representation for each entry is pooled using the student role query from $T_j$, matching the pair-conditioned inference score. For $n_k\geq2$, symmetric cross-entropies over $\mathbf{L}^{(k)}$ give
\begin{equation}
\mathcal{L}_{\mathrm{role}}=
\sum_{k\in\{a,r\}}\frac{1}{2}
\left(\mathcal{L}^{v\rightarrow t}_{k}+\mathcal{L}^{t\rightarrow v}_{k}\right),
\label{eq:role-loss}
\end{equation}
with the matched pairs on the diagonal. Roles with fewer than two valid samples make no contribution.

Let $\mathbf{z}^{x}_{ik}=\mathbf{z}^{x}_{k}(T_i)$ for $x\in\{s,p\}$. Feature distillation transfers each privileged target:
\begin{equation}
\mathcal{L}_{\mathrm{feat}}=
\frac{\sum_{i=1}^{B}\sum_{k\in\{a,r\}}g_k(T_i)
\lVert\mathbf{z}^{s}_{ik}-\mathbf{z}^{p}_{ik}\rVert_2^2}
{\max\!\left(1,\sum_{i=1}^{B}\sum_{k\in\{a,r\}}g_k(T_i)\right)}.
\label{eq:feature-kd}
\end{equation}
Stack valid role vectors as $\mathbf{Z}^{x}_{k}\in\mathbb{R}^{n_k\times d}$ and define $\mathbf{G}^{x}_{k}=\mathbf{Z}^{x}_{k}(\mathbf{Z}^{x}_{k})^{\top}$. Relational distillation preserves this batch geometry:
\begin{equation}
\mathcal{L}_{\mathrm{rel}}=
\sum_{k\in\{a,r\}:n_k\geq2}
{\rm SmoothL1}\!\left(\mathbf{G}^{s}_{k},\operatorname{sg}[\mathbf{G}^{p}_{k}]\right),
\label{eq:relation-kd}
\end{equation}
where ${\rm SmoothL1}$ is an elementwise robust discrepancy. ``Relational'' concerns example geometry in either role space, not only $k=r$~\citep{park2019rkd}.

Finally, let $\mathbf{t}^{0}_{g,i}$ be the normalized EOT embedding produced for $T_i$ by frozen pretrained CLIP. Global preservation constrains the adapted EOT channel by
\begin{equation}
\mathcal{L}_{\mathrm{pres}}=
\frac{1}{B}\sum_{i=1}^{B}
\left[1-\cos\!\left(\mathbf{t}_{g,i},\operatorname{sg}[\mathbf{t}^{0}_{g,i}]\right)\right].
\label{eq:preserve}
\end{equation}
The complete objective is
\begin{equation}
\mathcal{L}=\mathcal{L}_{\mathrm{role}}+\beta_{\mathrm{feat}}\mathcal{L}_{\mathrm{feat}}+\beta_{\mathrm{rel}}\mathcal{L}_{\mathrm{rel}}+\beta_{\mathrm{pres}}\mathcal{L}_{\mathrm{pres}},
\label{eq:total-loss}
\end{equation}
where all weights are nonnegative. Sensitivity analyses over the three loss weights $(\beta_{\mathrm{feat}},\beta_{\mathrm{rel}},\beta_{\mathrm{pres}})$ show stable
performance under the tested local perturbations. Role alignment provides visual grounding. Feature and relational distillation transfer per-example targets and batch geometry, respectively. Global preservation protects first-stage retrieval.

\subsection{Training and Inference}

Training parses captions offline, aligns dependency spans to BPE positions, and constructs $g_k(T)$ and $\mathcal{S}_k(T)$. The frozen lower text layers run once; the shared upper layers then use the student and privileged masks. Optimization updates the selected upper layers, role queries and projections, and visual pooler, while the image encoder and lower text layers remain frozen.

At inference, gallery features are precomputed. For text-to-image retrieval, the parser-free student encodes the query once into $\mathbf{t}_g$, $\mathbf{z}_a^s$, and $\mathbf{z}_r^s$. Equation~\ref{eq:global-score} retrieves top-$K$ images; only their patch features are loaded and reranked by Equations~\ref{eq:visual-pooling}--\ref{eq:fusion}. For image-to-text retrieval, the query image is encoded once into global and patch features, cached global caption vectors retrieve top-$K$ captions, and each candidate's cached student role vectors condition pooling over the same query-image patches. For text-only matching, we compare global EOT embeddings. At inference, only top-$K$ candidates undergo pair-dependent scoring. No parser is needed, and $K$ controls the trade-off between retrieval accuracy and inference cost.
\begin{table*}[t]
\centering
{
\small
\setlength{\tabcolsep}{1.4pt}
\begin{tabular*}{\textwidth}{@{\extracolsep{\fill}}lcccccccccc@{}}
\toprule
\multicolumn{1}{c}{Model} & \multicolumn{3}{c}{SugarCrepe} & \multicolumn{4}{c}{SugarCrepe++} & \multicolumn{1}{c}{IN1K} & \multicolumn{1}{c}{F30K} & \multicolumn{1}{c}{COCO} \\
\cmidrule(lr){2-4}\cmidrule(lr){5-8}\cmidrule(lr){9-9}\cmidrule(lr){10-10}\cmidrule(lr){11-11}
& Add & Replace & Swap & Replace-I2T & Replace-TOT & Swap-I2T & Swap-TOT & & & \\
\midrule
CLIP ViT-B/32 \citep{radford2021clip} & 73.0 & 80.0 & 62.7 & 69.5 & 60.5 & 45.7 & 27.4 & 63.3 & 89.0 & 65.4 \\
CLIP ViT-B/16 \citep{radford2021clip} & 72.7 & 80.4 & 62.5 & 70.1 & 60.2 & 43.8 & 23.9 & 68.4 & 90.9 & 67.6 \\
\addlinespace[1pt]
FG-CLIP \citep{xie2025fgclip}   & 84.7 & 85.1 & 69.9 & 75.8 & 67.5 & 51.5 & 38.2 & 69.0 & 95.8 & 78.4 \\
FineCLIP \citep{jing2024fineclip} & 85.4 & 85.3 & 66.8 & 72.8 & 68.7 & 43.9 & 26.8 & 55.8 & 93.5 & 79.0 \\
DreamLIP-3m \citep{zheng2024dreamlip} & 72.9 & 77.5 & 64.2 & 61.2 & 51.5 & 44.4 & 30.1 & 31.6 & 83.1 & 61.2 \\
FLAIR-3m \citep{xiao2025flair} & 80.6 & 81.4 & 70.9 & 66.3 & 57.5 & 49.5 & 35.2 & 33.7 & 90.4 & 71.5 \\
LLIP \citep{lavoie2024llip}   & 71.4 & 78.9 & 57.8 & 67.3 & 56.8 & 40.8 & 27.3 & 60.8 & 90.2 & 67.5 \\
\addlinespace[1pt]
CE-CLIP \cite{zhang2024contrasting} & 92.9 & 87.0 & 74.9 & 56.5 & 67.0 & 34.3 & 32.5 & 40.4 & 87.4 & 71.9 \\
NegCLIP \citep{yuksekgonul2023bags} & 85.8 & 85.0 & \underline{75.3} & 69.1 & 70.9 & 53.4 & 39.1 & 55.7 & 92.4 & 73.9 \\
CLIC \citep{peleg2025clic}    & 89.8 & 85.8 & 72.5 & 76.6 & 58.1 & \underline{59.0} & 27.0 & 66.6 & 91.1 & 67.4 \\
DAC-SAM \citep{doveh2023dac} & 91.6 & 87.0 & 73.5 & 52.4 & 60.2 & 30.6 & 18.4 & 52.3 & 84.0 & 58.8 \\
DAC-LLM \citep{doveh2023dac} & 93.7 & \underline{89.5} & 74.6 & 53.7 & 59.6 & 32.2 & 18.1 & 51.1 & 83.7 & 59.0 \\
CoN-CLIP \citep{singh2025conclip} & 82.4 & 77.4 & 62.4 & 68.1 & 70.1 & 45.2 & 28.0 & 63.7 & 86.0 & 61.2 \\
TripletCLIP \citep{patel2024tripletclip} & 88.3 & 87.0 & 69.9 & 69.9 & 69.4 & 41.4 & 28.5 & 45.9 & 81.7 & 54.4 \\
\addlinespace[1pt]
C2LIP \citep{pham2026c2lip}    & \underline{94.2} & 88.3 & 73.1 & \underline{79.7} & \textbf{75.3} & 55.2 & \underline{44.2} & \textbf{73.5} & \textbf{97.0} & \underline{82.7} \\
\midrule
\textbf{S3D-CLIP (global)}  & 91.7 & 87.8 & 75.1 & 78.3 & \underline{74.5} & 58.9 & \textbf{44.7} & 69.3 & \underline{96.1} & 80.9 \\
\textbf{S3D-CLIP (role)} & \textbf{95.1} & \textbf{90.3} & \textbf{78.6} & \textbf{80.4} & \underline{74.5} & \textbf{61.3} & \textbf{44.7} & \underline{72.9} & \textbf{97.0} & \textbf{83.1} \\
\bottomrule
\end{tabular*}
}
\caption{Performance comparison of ViT-B-based models. SugarCrepe and SugarCrepe++ report accuracy, ImageNet-1K reports top-1 accuracy, and Flickr30K and MSCOCO report mean Recall@5. S3D-CLIP-role outperforms the same-checkpoint global mode on every image-conditioned task and attains the best or tied-best result on eight of ten metrics while retaining strong zero-shot classification and image--text retrieval. Notably, S3D-CLIP does not rely on specially constructed hard negatives.}
\label{tab:main-results}
\end{table*}
\section{Experiments}
\label{sec:experiments}

\subsection{Experimental Setup}

All S3D-CLIP variants are initialized from CLIP ViT-B/32~\citep{radford2021clip} and fine-tuned at $224\!\times\!224$ on the MSCOCO Karpathy train split~\citep{lin2014coco}, excluding restval. We freeze the image encoder and text Transformer blocks 1--9. Attribute and relation role queries are inserted between blocks 9 and 10. Text blocks 10--12, the role queries, role projections, and the visual pooler remain trainable. We optimize the model for eight epochs using AdamW with an effective batch size of 256. All training experiments were conducted on a single NVIDIA GeForce RTX 4090 GPU. The learning rates are $5\!\times\!10^{-6}$ for pretrained parameters and $10^{-4}$ for newly introduced modules. We set $\tau_{\rm role}=0.07$, $(\lambda_a,\lambda_r)=(0.20,0.15)$, $K=50$, and $(\beta_{\rm feat},\beta_{\rm rel},\beta_{\rm pres})=(1,0.5,10)$. The checkpoint, fusion weights, and shortlist size $K$ are selected on the MSCOCO Karpathy validation split. All S3D-CLIP results in Tables~1--3 are averaged over three random
seeds $\{64,65,66\}$. 

\paragraph{Data pre-processing.}
We parse each original caption offline with spaCy and traverse its dependency tree to extract attribute and relation evidence for the privileged path. Character spans align parser tokens with CLIP BPE positions to form both support sets. Invalid or truncated routes are excluded from the corresponding losses.

\paragraph{Baselines.}
From the same trained S3D-CLIP checkpoint, we define two evaluation modes. \emph{S3D-CLIP-global} performs single-stage matching using only the global similarity $s_g$. \emph{S3D-CLIP-role} uses the fused matching score $s_{\rm rr}$. For large candidate sets in bidirectional retrieval and image classification over class prompts, $s_g$ first selects the top-$K$ candidates and $s_{\rm rr}$ then reranks the shortlist. This same-checkpoint comparison isolates the effect of role-aware scoring. All subsequent evaluations are based on these two modes. For external comparisons, we prioritize methods with the same backbone or a comparable parameter count and use checkpoints fine-tuned on MSCOCO whenever available. The comparison models are listed in Table~\ref{tab:main-results}.

\paragraph{Benchmarks and evaluation metrics.}
To ensure fair and reproducible comparisons, we evaluate all methods in a common environment using CLIP Benchmark~\citep{cherti2025clipbenchmark}. We evaluate compositionality on SugarCrepe~\citep{hsieh2023sugarcrepe}, SugarCrepe++~\citep{dumpala2024sugarcrepepp}, ARO~\citep{yuksekgonul2023bags}, and Winoground~\citep{thrush2022winoground}. Bidirectional image--text retrieval is evaluated on Flickr30K~\citep{young2014flickr30k} and MSCOCO, while zero-shot classification is evaluated on ImageNet-1K~\citep{deng2009imagenet}. Because S3D-CLIP is fine-tuned on MSCOCO, Flickr30K constitutes the cross-dataset zero-shot retrieval setting. The held-out MSCOCO test set is additionally included to assess retrieval across more than one dataset.

SugarCrepe++ evaluates both image-to-text (I2T) and text-to-text (TOT) matching. For TOT, both \emph{S3D-CLIP-global} and \emph{S3D-CLIP-role} compute text-to-text similarities using their EOT global text embeddings. All remaining task-specific procedures follow the default CLIP Benchmark settings.

\begin{table*}[t]
\centering
{
\small
\setlength{\tabcolsep}{1.4pt}
\begin{tabular*}{\textwidth}{@{\extracolsep{\fill}}lcccccccc@{}}
\toprule
\multicolumn{1}{c}{Model} & \multicolumn{5}{c}{ARO} & \multicolumn{3}{c}{Winoground} \\
\cmidrule(lr){2-6}\cmidrule(lr){7-9}
& VG-R & VG-A & ARO-core & C-Ord. & F-Ord. & Text & Image & Group \\
\midrule
CLIP~\citep{radford2021clip} & 59.9 & 62.9 & 61.4 & 47.9 & 59.0 & 31.2 & 11.0 & 8.7 \\
NegCLIP \citep{yuksekgonul2023bags} & 81.1 & 70.9 & 76.0 & 85.5 & 90.9 & 30.2 & 11.0 & 8.0 \\
DAC-LLM \citep{doveh2023dac} & 81.3 & 73.9 & 77.6 & 94.4 & 95.4 & 22.5 & 10.5 & 4.7 \\
GCS-300K \citep{jia2025gcs} & 85.7 & 73.4 & 79.6 & 94.6 & 95.6 & 32.8 & \underline{19.5} & 10.0 \\
\midrule
\textbf{S3D-CLIP (global)} & \underline{88.6} & \underline{83.4} & \underline{86.0} & \underline{95.7} & \underline{95.8} & \underline{33.7} & 16.3 & \underline{10.6} \\
\textbf{S3D-CLIP (role)}   & \textbf{93.1} & \textbf{96.3} & \textbf{94.7} & \textbf{96.2} & \textbf{96.8} & \textbf{38.8} & \textbf{23.1} & \textbf{15.9} \\
\bottomrule
\end{tabular*}
}
\caption{Attribute binding and syntactic relation performance. We compare S3D-CLIP with composition-aware baselines on ARO and Winoground. S3D-CLIP-role attains the best result on every reported metric. Relative to the same-checkpoint global mode, its gains are concentrated on attribute and relation binding rather than the auxiliary order controls.}
\label{tab:binding-relations}
\end{table*}

\subsection{Main Experiments}

\paragraph{Comparison with ViT-B baselines.}
Table~\ref{tab:main-results} compares S3D-CLIP with ViT-B-scale baselines. The final two rows provide the most direct comparison because S3D-CLIP-global and S3D-CLIP-role share the same architecture, MSCOCO fine-tuning data, and checkpoint, differing only in their matching strategy. S3D-CLIP-global uses the global similarity $s_g$ alone, whereas S3D-CLIP-role additionally applies role-query-conditioned attention-based visual pooling and fuses the attribute and relation subspace similarities into $s_{\rm rr}$. S3D-CLIP-role outperforms or matches S3D-CLIP-global on every reported task. Across the five I2T compositional tests, it improves performance by 2.1--3.5 points and yields modest gains in retrieval and classification. Both variants use EOT global text embeddings for SugarCrepe++ TOT, resulting in identical TOT scores. These results show the benefit of role-aware matching and indicate that the parser-free student retains useful syntax-guided attribute and relation structure.

Across the full table, S3D-CLIP-role falls short of the highest score only on SugarCrepe++ Replace-TOT and ImageNet-1K. It is slightly below C2LIP on Replace-TOT, where the text-only protocol excludes role-conditioned visual pooling and role-subspace matching. On ImageNet-1K, it remains slightly below C2LIP but above S3D-CLIP-global. We believe this mainly reflects the object-centric nature of ImageNet-1K, which provides limited scope for attribute and relation binding. Overall, S3D-CLIP-role delivers the strongest aggregate performance
within the evaluated comparison set, highlighting the effectiveness of the attribute and relation subspaces while retaining strong zero-shot classification and image--text retrieval.

\paragraph{Comparison of attribute binding and syntactic relation understanding.}
Table~\ref{tab:binding-relations} evaluates S3D-CLIP on ARO and Winoground, which probe complementary aspects of compositional understanding. In ARO, VG-A tests whether attributes are bound to the correct objects, whereas VG-R tests whether relations and their participants are correctly matched. COCO-Order and Flickr30K-Order are retained as auxiliary controls for word-order sensitivity. We define ARO-core as the unweighted mean of VG-A and VG-R to give equal importance to attribute binding and relation understanding without allowing the order controls to dominate the compositional comparison. Winoground pairs two images with two captions composed of the same words but different structures. It requires matching in both directions, with Group accuracy requiring both the Text and Image criteria to be satisfied. S3D-CLIP-role achieves the best performance across all ARO and Winoground metrics. Relative to the same-checkpoint global mode, its largest gain occurs on VG-A, accompanied by clear improvements on VG-R and all three Winoground criteria, while the auxiliary order metrics change only marginally. This pattern suggests that role-aware matching mainly strengthens grounded attribute binding and structural relation matching rather than generic word-order sensitivity. These complementary gains are consistent with the intended joint contribution of the attribute and relation subspaces to compositional image--text matching.

\begin{figure}[t]
    \centering
    \includegraphics[width=\columnwidth]{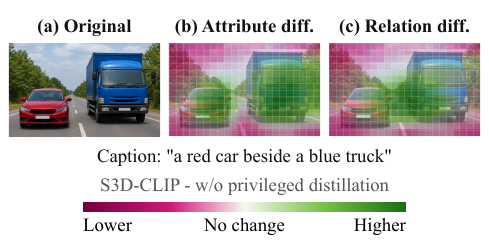}
    \caption{Role-conditioned patch-weight redistribution. (a) Input image paired with the caption ``a red car beside a blue truck.'' (b,c) Signed patch-weight differences between S3D-CLIP and the matched role-query baseline for the attribute and relation queries, respectively.}
    \label{fig:role-attention}
\end{figure}

\paragraph{Qualitative Results.}
Figure~\ref{fig:role-attention} shows signed patch-weight differences between S3D-CLIP and a matched role-query baseline, with green, violet, and white indicating higher, lower, and nearly unchanged S3D-CLIP weights, respectively. The baseline retains the student role queries and visual pooler but omits the privileged path and distillation losses. The attribute map emphasizes the bodies of the red car and blue truck, aligning with the caption's color attributes. In contrast, the relation map assigns higher weights to both vehicles and the intervening road context associated with ``beside.'' These patterns are consistent with complementary evidence allocation across the attribute and relation subspaces.

\begin{figure}[t]
    \centering
    \includegraphics[width=\columnwidth]{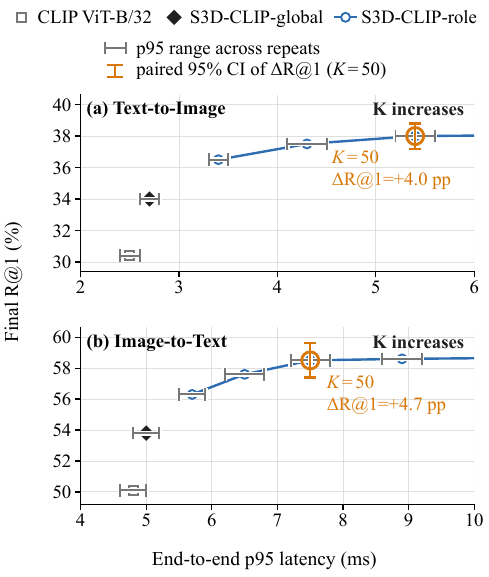}
    \caption{Accuracy--latency trade-off for two-stage retrieval on MSCOCO. Panels (a) and (b) show text-to-image and image-to-text retrieval, respectively. Horizontal whiskers show repeated p95 latency ranges, and vertical whiskers show paired 95\% CIs for the R@1 gains over S3D-CLIP-global.}
    \label{fig:inference-efficiency}
\end{figure}

\paragraph{Two-stage inference efficiency.}
We vary shortlist size $K$ on the MSCOCO Karpathy 5K test set to measure the accuracy--latency trade-off in both retrieval directions (Figure~\ref{fig:inference-efficiency}). Global similarity selects the top-$K$ candidates for role-conditioned reranking. The blue curves trace S3D-CLIP-role across reranking depths, while separate markers denote CLIP ViT-B/32 and S3D-CLIP-global. At $K=50$, first-stage Recall@50 reaches 94.6\% and 98.8\% for text-to-image and image-to-text retrieval, respectively. Beyond this point, R@1 quickly saturates while inference latency continues to increase, supporting $K=50$ as a favorable operating point.

\subsection{Ablation Studies}

\begin{table}[t]
\centering
\small
\setlength{\tabcolsep}{0.7pt}
\begin{tabular*}{\columnwidth}{@{\extracolsep{\fill}}lccccc@{}}
\toprule
Variant & RC & S++ & Token & F30K & IN1K \\
\midrule
CLIP ViT-B/32                     & 67.7 & 57.6 & \textemdash & 89.0 & 63.3 \\
Global fine-tuning                & 74.6 & 63.3 & \textemdash & 91.1 & 65.8 \\
No privileged path                & 81.8 & 64.5 & 34.9 & 94.5 & 68.7 \\
Random matched mask               & 79.4 & 65.8 & 31.4 & 94.9 & 67.4 \\
No feature distillation           & 87.8 & 67.1 & 49.8 & 96.1 & 67.7 \\
No relational distillation        & 87.1 & 69.3 & 52.0 & 94.8 & 67.1 \\
No preservation loss              & \textbf{92.3} & 67.8 & 64.4 & 94.1 & 66.5 \\
Static patch pooling              & 88.6 & 69.1 & 64.4 & 95.3 & 68.2 \\
Full S3D-CLIP (global)            & 85.3 & 68.6 & \textbf{65.3} & 96.1 & 69.3 \\
Full S3D-CLIP (role)              & 90.7 & \textbf{70.9} & \textbf{65.3} & \textbf{97.0} & \textbf{72.9} \\
\bottomrule
\end{tabular*}
\caption{Core ablations (\%). Token denotes TokenRole-AUPRC, F30K reports mean bidirectional R@5 on Flickr30K, and IN1K reports top-1 accuracy on ImageNet-1K. Dashes indicate absent role queries.}
\label{tab:ablation}
\end{table}

Table~\ref{tab:ablation} tests parser-free role transfer and individual components. All trained variants share the data, training schedule, selection protocol, and paired seeds. Each ablation fixes inference hyperparameters and all other components. The global and role modes differ only in scoring at a shared checkpoint.

For TokenRole-AUPRC, only the parser-free student path processes the held-out captions; BPE-aligned dependency supports are loaded afterward as evaluation labels. For each role, $\mathrm{AUPRC}_k$ is the pooled-micro average precision between normalized student query-to-token attention and the corresponding support labels:
\begin{equation}
\mathrm{TokenRole\text{-}AUPRC}
=\frac{\mathrm{AUPRC}_{\rm attr}+\mathrm{AUPRC}_{\rm rel}}{2}.
\label{eq:tokenrole-auprc}
\end{equation}
TokenRole-AUPRC measures structural transfer fidelity. We additionally define RC and S++ to evaluate compositional understanding across ablation variants. RC averages the SugarCrepe Add, Replace, and Swap accuracies together with ARO VG-A and VG-R. S++ averages the SugarCrepe++ Replace-I2T and Swap-I2T accuracies. Zero-shot image--text retrieval and classification are evaluated on Flickr30K and ImageNet-1K, respectively.

The shared-checkpoint role mode raises RC and S++ by 5.4 and 2.3 points over global scoring without changing TokenRole-AUPRC. Removing the privileged path or using matched random masks greatly reduces TokenRole-AUPRC, whereas removing either distillation term causes smaller drops. These results indicate that syntactic supervision and both distillation objectives support parser-free role transfer. Static pooling largely preserves TokenRole-AUPRC but lowers downstream metrics, indicating the benefit of role-conditioned pooling. Removing global preservation maximizes RC but weakens S++, retrieval, and classification, reflecting a compositionality--generality trade-off.
\section{Conclusion}

In this work, we introduce S3D-CLIP, a Syntactically-Steered Subspace Distillation framework that improves compositional image--text matching while retaining scalable global retrieval. Dependency-derived attribute and relation supervision is used only during training and transferred through feature and relational distillation to parser-free student roles. These roles define cross-modal subspaces through role-conditioned visual pooling; a global preservation objective anchors CLIP's global representation, and top-$K$ reranking confines pair-dependent computation to a shortlist. Among the evaluated ViT-B-scale models, S3D-CLIP performs best overall, particularly on grounded attribute binding and inter-object relations, while retaining strong zero-shot classification and bidirectional retrieval. Future work could extend the framework to compositional structures beyond attributes and relations.

\section*{Acknowledgments}
This work is supported by National Key Research and Development Program of China (2023YFB4704100). This study is also supported by (1) Shanghai Engineering Research Center of AI \& Robotics, Fudan University, China, and (2) Engineering Research Center of AI \& Robotics, Ministry of Education, China.

\bibliography{s3d_refs}

@inproceedings{radford2021clip,
  title={Learning transferable visual models from natural language supervision},
  author={Radford, Alec and Kim, Jong Wook and Hallacy, Chris and Ramesh, Aditya and Goh, Gabriel and Agarwal, Sandhini and Sastry, Girish and Askell, Amanda and Mishkin, Pamela and Clark, Jack and others},
  booktitle={International conference on machine learning},
  pages={8748--8763},
  year={2021},
  organization={PmLR}
}

@inproceedings{zhang2024contrasting,
  title={Contrasting intra-modal and ranking cross-modal hard negatives to enhance visio-linguistic compositional understanding},
  author={Zhang, Le and Awal, Rabiul and Agrawal, Aishwarya},
  booktitle={2024 IEEE/CVF Conference on Computer Vision and Pattern Recognition (CVPR)},
  pages={13774--13784},
  year={2024},
  organization={IEEE}
}

@inproceedings{yuksekgonul2023bags,
title={When and Why Vision-Language Models Behave like Bags-Of-Words, and What to Do About It?},
author={Mert Yuksekgonul and Federico Bianchi and Pratyusha Kalluri and Dan Jurafsky and James Zou},
booktitle={The Eleventh International Conference on Learning Representations },
year={2023},
url={https://openreview.net/forum?id=KRLUvxh8uaX}
}

@inproceedings{thrush2022winoground,
  title={Winoground: Probing vision and language models for visio-linguistic compositionality},
  author={Thrush, Tristan and Jiang, Ryan and Bartolo, Max and Singh, Amanpreet and Williams, Adina and Kiela, Douwe and Ross, Candace},
  booktitle={Proceedings of the IEEE/CVF Conference on Computer Vision and Pattern Recognition},
  pages={5238--5248},
  year={2022}
}

@article{hsieh2023sugarcrepe,
  title={Sugarcrepe: Fixing hackable benchmarks for vision-language compositionality},
  author={Hsieh, Cheng-Yu and Zhang, Jieyu and Ma, Zixian and Kembhavi, Aniruddha and Krishna, Ranjay},
  journal={Advances in neural information processing systems},
  volume={36},
  pages={31096--31116},
  year={2023}
}

@inproceedings{dumpala2024sugarcrepepp,
title={{SUGARCREPE}++ Dataset: Vision-Language Model Sensitivity to Semantic and Lexical Alterations},
author={Sri Harsha Dumpala and Aman Jaiswal and Chandramouli Shama Sastry and Evangelos Milios and Sageev Oore and Hassan Sajjad},
booktitle={The Thirty-eight Conference on Neural Information Processing Systems Datasets and Benchmarks Track},
year={2024},
url={https://openreview.net/forum?id=8J8w43S9kr}
}

@inproceedings{kamath2023textencoders,
  title={Text encoders bottleneck compositionality in contrastive vision-language models},
  author={Kamath, Amita and Hessel, Jack and Chang, Kai-Wei},
  booktitle={Proceedings of the 2023 Conference on Empirical Methods in Natural Language Processing},
  pages={4933--4944},
  year={2023}
}

@article{huang2024structureclip,
  title={Structure-clip: Towards scene graph knowledge to enhance multi-modal structured representations},
  author={Huang, Yufeng and Tang, Jiji and Chen, Zhuo and Zhang, Rongsheng and Zhang, Xinfeng and Chen, Weijie and Zhao, Zeng and Zhao, Zhou and Lv, Tangjie and Hu, Zhipeng and others},
  journal={Proceedings of the AAAI Conference on Artificial Intelligence},
  volume={38},
  number={3},
  pages={2417--2425},
  year={2024}
}

@article{oldfield2023pos,
  title={Parts of speech--grounded subspaces in vision-language models},
  author={Oldfield, James and Tzelepis, Christos and Panagakis, Yannis and Nicolaou, Mihalis and Patras, Ioannis},
  journal={Advances in Neural Information Processing Systems},
  volume={36},
  pages={2700--2724},
  year={2023}
}

@inproceedings{yao2022filip,
title={{FILIP}: Fine-grained Interactive Language-Image Pre-Training},
author={Lewei Yao and Runhui Huang and Lu Hou and Guansong Lu and Minzhe Niu and Hang Xu and Xiaodan Liang and Zhenguo Li and Xin Jiang and Chunjing Xu},
booktitle={International Conference on Learning Representations},
year={2022},
url={https://openreview.net/forum?id=cpDhcsEDC2}
}

@article{peleg2025clic,
  title={Advancing compositional awareness in clip with efficient fine-tuning},
  author={Peleg, Amit and Singh, Naman Deep and Hein, Matthias},
  journal={Advances in Neural Information Processing Systems},
  volume={38},
  pages={56959--56998},
  year={2026}
}

@article{patel2024tripletclip,
  title={Tripletclip: Improving compositional reasoning of clip via synthetic vision-language negatives},
  author={Patel, Maitreya and Kusumba, Abhiram and Cheng, Sheng and Kim, Changhoon and Gokhale, Tejas and Baral, Chitta and Yang, Yezhou},
  journal={Advances in neural information processing systems},
  volume={37},
  pages={32731--32760},
  year={2024}
}

@inproceedings{berasi2025notonlytext,
  title={Not only text: Exploring compositionality of visual representations in vision-language models},
  author={Berasi, Davide and Farina, Matteo and Mancini, Massimiliano and Ricci, Elisa and Strisciuglio, Nicola},
  booktitle={Proceedings of the Computer Vision and Pattern Recognition Conference},
  pages={24917--24927},
  year={2025}
}

@inproceedings{kim2026uncha,
  title={Uncertainty-guided Compositional Alignment with Part-to-Whole Semantic Representativeness in Hyperbolic Vision-Language Models},
  author={Kim, Hayeon and Jang, Ji Ha and Kim, Junghun James and Chun, Se Young},
  booktitle={Third Workshop on Visual Concepts},
  year={2026}
}

@inproceedings{zohra2026bclip,
    author    = {Zohra, Fatimah and Zhao, Chen and Itani, Hani and Ghanem, Bernard},
    title     = {b-CLIP: Text-Conditioned Contrastive Learning for Multi-Granular Vision-Language Alignment},
    booktitle = {Proceedings of the IEEE/CVF Conference on Computer Vision and Pattern Recognition (CVPR)},
    month     = {June},
    year      = {2026},
    pages     = {680-689}
}

@inproceedings{li2025sparcl,
  title={Enhancing vision-language compositional understanding with multimodal synthetic data},
  author={Li, Haoxin and Li, Boyang},
  booktitle={Proceedings of the Computer Vision and Pattern Recognition Conference},
  pages={24849--24861},
  year={2025}
}

@inproceedings{pham2026c2lip,
    author    = {Pham, Hai X. and Hoffmann, David T. and Guerrero, Ricardo and Martinez, Brais},
    title     = {No Hard Negatives Required: Concept Centric Learning Leads to Compositionality without Degrading Zero-shot Capabilities of Contrastive Models},
    booktitle = {Proceedings of the IEEE/CVF Conference on Computer Vision and Pattern Recognition (CVPR)},
    month     = {June},
    year      = {2026},
    pages     = {33901-33910}
}

@inproceedings{guo2024vlde,
  title={Visual-linguistic dependency encoding for image-text retrieval},
  author={Guo, Wenxin and Zhang, Lei and Zhang, Kun and Liu, Yi and Mao, Zhendong},
  booktitle={Proceedings of the 2024 Joint International Conference on Computational Linguistics, Language Resources and Evaluation (LREC-COLING 2024)},
  pages={17384--17396},
  year={2024}
}

@inproceedings{parascandolo2025cogt,
title={Causal Graphical Models for Vision-Language Compositional Understanding},
author={Fiorenzo Parascandolo and Nicholas Moratelli and Enver Sangineto and Lorenzo Baraldi and Rita Cucchiara},
booktitle={The Thirteenth International Conference on Learning Representations},
year={2025},
url={https://openreview.net/forum?id=haJHr4UsQX}
}

@inproceedings{hu2025degla,
  title={Decoupled global-local alignment for improving compositional understanding},
  author={Hu, Xiaoxing and Yang, Kaicheng and Wang, Jun and Xu, Haoran and Feng, Ziyong and Wang, Yupei},
  booktitle={Proceedings of the 33rd ACM International Conference on Multimedia},
  pages={3251--3260},
  year={2025}
}

@inproceedings{li2026macco,
  title={Cross-Modal Masked Compositional Concept Modeling for Enhancing Visio-Linguistic Compositionality},
  author={Li, Wei and Huang, Zhen and Tian, Xinmei},
  booktitle={Proceedings of the 64th Annual Meeting of the Association for Computational Linguistics (Volume 1: Long Papers)},
  pages={32284--32308},
  year={2026}
}

@inproceedings{lopezpaz2016lupi,
  title     = {{Unifying Distillation and Privileged Information}},
  author    = {Lopez-Paz, David and Bottou, L{\'e}on and Sch{\"o}lkopf, Bernhard and Vapnik, Vladimir},
  booktitle = {International Conference on Learning Representations},
  year      = {2016},
  url       = {https://mlanthology.org/iclr/2016/lopezpaz2016iclr-unifying/}
}

@inproceedings{park2019rkd,
  title={Relational knowledge distillation},
  author={Park, Wonpyo and Kim, Dongju and Lu, Yan and Cho, Minsu},
  booktitle={Proceedings of the IEEE/CVF conference on computer vision and pattern recognition},
  pages={3967--3976},
  year={2019}
}

@inproceedings{lin2014coco,
  title={Microsoft coco: Common objects in context},
  author={Lin, Tsung-Yi and Maire, Michael and Belongie, Serge and Hays, James and Perona, Pietro and Ramanan, Deva and Doll{\'a}r, Piotr and Zitnick, C Lawrence},
  booktitle={European conference on computer vision},
  pages={740--755},
  year={2014},
  organization={Springer}
}

@article{young2014flickr30k,
  title={From image descriptions to visual denotations: New similarity metrics for semantic inference over event descriptions},
  author={Young, Peter and Lai, Alice and Hodosh, Micah and Hockenmaier, Julia},
  journal={Transactions of the association for computational linguistics},
  volume={2},
  pages={67--78},
  year={2014}
}

@inproceedings{deng2009imagenet,
  title={Imagenet: A large-scale hierarchical image database},
  author={Deng, Jia and Dong, Wei and Socher, Richard and Li, Li-Jia and Li, Kai and Fei-Fei, Li},
  booktitle={2009 IEEE conference on computer vision and pattern recognition},
  pages={248--255},
  year={2009},
  organization={Ieee}
}

@inproceedings{jia2025gcs,
  title={A visual leap in clip compositionality reasoning through generation of counterfactual sets},
  author={Jia, Zexi and Huang, Chuanwei and Fei, Hongyan and Zhu, Yeshuang and Yuan, Zhiqiang and Deng, Ying and Zhang, Jiapei and Zhang, Jinchao and Zhou, Jie},
  booktitle={Proceedings of the IEEE/CVF International Conference on Computer Vision},
  pages={23498--23507},
  year={2025}
}

@inproceedings{li2025perceive,
  title={Exploring how generative mllms perceive more than clip with the same vision encoder},
  author={Li, Siting and Koh, Pang Wei and Du, Simon Shaolei},
  booktitle={Proceedings of the 63rd Annual Meeting of the Association for Computational Linguistics (Volume 1: Long Papers)},
  pages={10101--10119},
  year={2025}
}

@inproceedings{xie2025fgclip,
title={{FG}-{CLIP}: Fine-Grained Visual and Textual Alignment},
author={Chunyu Xie and Bin Wang and Fanjing Kong and Jincheng Li and Dawei Liang and Gengshen Zhang and Dawei Leng and Yuhui Yin},
booktitle={Forty-second International Conference on Machine Learning},
year={2025},
url={https://openreview.net/forum?id=eih5Gy3Pjt}
}

@article{jing2024fineclip,
  title={Fineclip: Self-distilled region-based clip for better fine-grained understanding},
  author={Jing, Dong and He, Xiaolong and Luo, Yutian and Fei, Nanyi and Yang, Guoxing and Wei, Wei and Zhao, Huiwen and Lu, Zhiwu},
  journal={Advances in Neural Information Processing Systems},
  volume={37},
  pages={27896--27918},
  year={2024}
}

@inproceedings{zheng2024dreamlip,
  title={Dreamlip: Language-image pre-training with long captions},
  author={Zheng, Kecheng and Zhang, Yifei and Wu, Wei and Lu, Fan and Ma, Shuailei and Jin, Xin and Chen, Wei and Shen, Yujun},
  booktitle={European Conference on Computer Vision},
  pages={73--90},
  year={2024},
  organization={Springer}
}

@inproceedings{xiao2025flair,
    author    = {Xiao, Rui and Kim, Sanghwan and Georgescu, Mariana-Iuliana and Akata, Zeynep and Alaniz, Stephan},
    title     = {FLAIR: VLM with Fine-grained Language-informed Image Representations},
    booktitle = {Proceedings of the IEEE/CVF Conference on Computer Vision and Pattern Recognition (CVPR)},
    month     = {June},
    year      = {2025},
    pages     = {24884-24894}
}

@inproceedings{lavoie2024llip,
title={Modeling Caption Diversity in Contrastive Vision-Language Pretraining},
author={Samuel Lavoie and Polina Kirichenko and Mark Ibrahim and Mido Assran and Andrew Gordon Wilson and Aaron Courville and Nicolas Ballas},
booktitle={Forty-first International Conference on Machine Learning},
year={2024},
url={https://openreview.net/forum?id=iaV2fU6Dif}
}

@article{doveh2023dac,
  title={Dense and aligned captions (dac) promote compositional reasoning in vl models},
  author={Doveh, Sivan and Arbelle, Assaf and Harary, Sivan and Herzig, Roei and Kim, Donghyun and Cascante-Bonilla, Paola and Alfassy, Amit and Panda, Rameswar and Giryes, Raja and Feris, Rogerio and others},
  journal={Advances in Neural Information Processing Systems},
  volume={36},
  pages={76137--76150},
  year={2023}
}

@inproceedings{singh2025conclip,
  title={Learning the Power of ``No'': Foundation Models with Negations},
  author={Singh, Jaisidh and Shrivastava, Ishaan and Vatsa, Mayank and Singh, Richa and Bharati, Aparna},
  booktitle={2025 IEEE/CVF Winter Conference on Applications of Computer Vision (WACV)},
  pages={8002--8012},
  year={2025},
  organization={IEEE}
}

@misc{cherti2025clipbenchmark,
  author       = {Cherti, Mehdi and
                  Beaumont, Romain},
  title        = {CLIP benchmark},
  month        = may,
  year         = 2025,
  publisher    = {Zenodo},
  doi          = {10.5281/zenodo.15403103},
  url          = {https://doi.org/10.5281/zenodo.15403103},
  swhid        = {swh:1:dir:8cf49a5dd06f59224844a1e767337a1d14ee56c2;origin=https://doi.org/10.5281/zenodo.15403102;visit=swh:1:snp:dd153b26f702d614346bf814f723d59fef3d77a2;anchor=swh:1:rel:cff2aeb98f42583b44fdab5374e9fa71793f2cff;path=CLIP\_benchmark-main},
}

@inproceedings{kang2025ideal,
  title={Is CLIP ideal? No. Can we fix it? Yes!},
  author={Kang, Raphi and Song, Yue and Gkioxari, Georgia and Perona, Pietro},
  booktitle={Proceedings of the IEEE/CVF International Conference on Computer Vision},
  pages={22436--22446},
  year={2025}
}

@misc{miranda2026inference,
  title={Revisiting Compositionality in Dual-Encoder Vision-Language Models: The Role of Inference}, 
  author={Imanol Miranda and Ander Salaberria and Eneko Agirre and Gorka Azkune},
  year={2026},
  eprint={2604.11496},
  archivePrefix={arXiv},
  primaryClass={cs.CV},
  url={https://arxiv.org/abs/2604.11496}
}

\end{document}